%% file: main_arxiv.tex
\documentclass[letterpaper,10pt,conference]{ieeeconf}
\IEEEoverridecommandlockouts
\usepackage[T1]{fontenc}
\usepackage{mathptmx}
\usepackage{amsmath,amssymb,graphicx,booktabs,multirow,cite}
\usepackage{tabularx}
\usepackage{siunitx}
\usepackage[hidelinks,pdfcreator={},pdfproducer={}]{hyperref}
\ifdefined\pdfinfoomitdate\pdfinfoomitdate=1\relax\fi
\ifdefined\pdftrailerid\pdftrailerid{}\fi
\ifdefined\pdfsuppressptexinfo\pdfsuppressptexinfo=15\relax\fi
\title{\LARGE\bf RITE: Relation-Informed Teacher Evidence-based Continual Multi-Teacher Distillation for Field Robot Onboard Perception}
\author{Yiyuan Lin, Cole Regnier, David Combs, Kaitlin Gold, and Yu Jiang%
\thanks{The authors are with Cornell University.}}
\makeatletter
\IEEEaftertitletext{
\begin{minipage}{\textwidth}\def\@captype{figure}
\centering
\includegraphics[width=\textwidth]{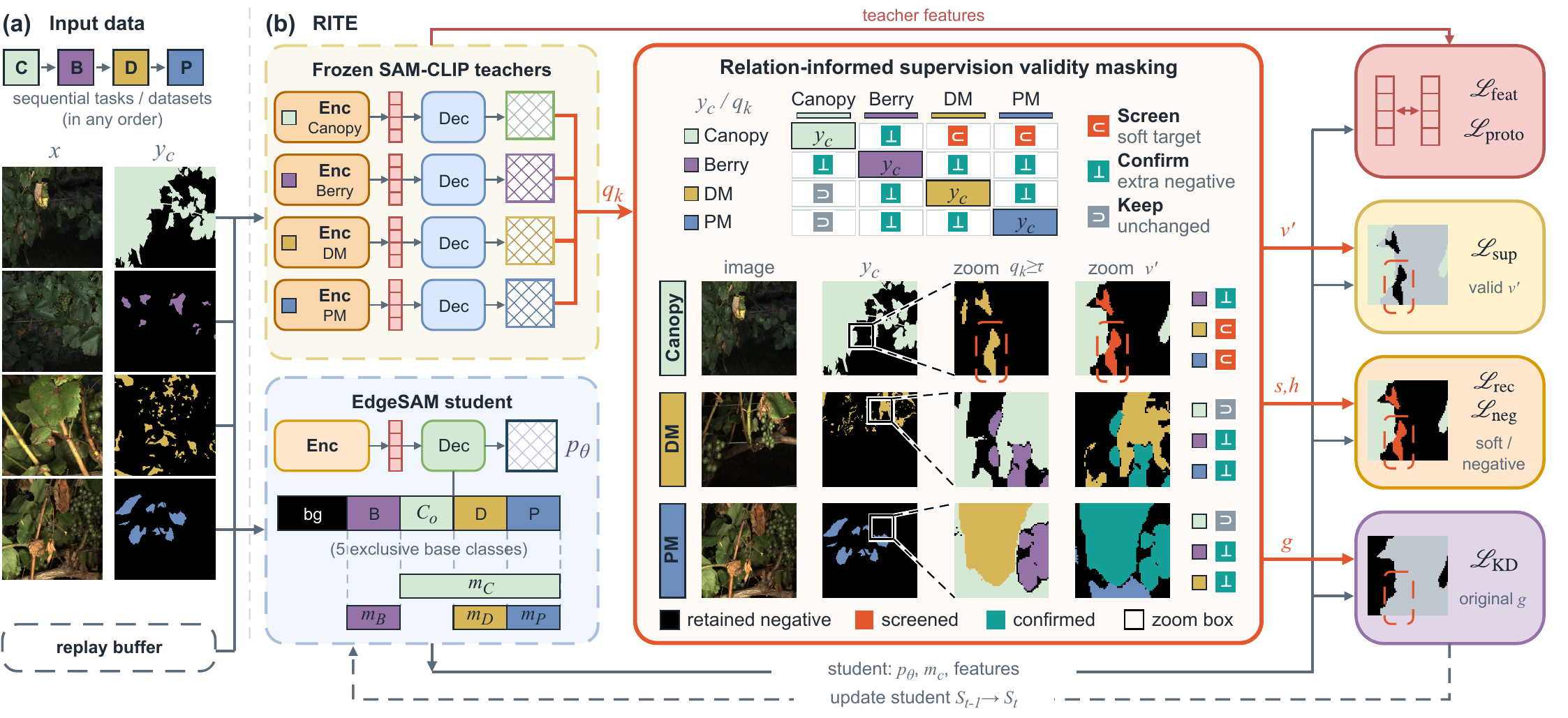}
\caption{Overview of Relation-Informed Teacher Evidence (RITE). (a) Datasets, each labeling one class, arrive sequentially in any order, and a bounded replay buffer keeps earlier samples. (b) The EdgeSAM student predicts five mutually exclusive base classes, which are summed into the four class probabilities $m_c$, and the frozen SAM-CLIP teachers received so far provide foreground probabilities $q_k$. Relation-informed supervision validity masking (center) treats each negative pixel by the relation between the annotated class (row) and each teacher (column): a confident subclass teacher contradicts the label ($\subset$, screen), a confident disjoint-class teacher confirms it ($\perp$, confirm), and a superclass teacher is uninformative ($\supset$, keep). Three training images annotated for canopy, DM, and PM show the confident predictions of the other teachers ($q_k\geq\tau$) and the resulting masks.}
\label{fig:framework}
\end{minipage}
\vspace{\baselineskip}
}
\makeatother
\begin{document}
\maketitle
\thispagestyle{empty}
\pagestyle{empty}
\begin{abstract}
\input{sections/abstract}
\end{abstract}
\input{sections/intro}
\input{sections/related_work}
\input{sections/problem_formulation}
\input{sections/method}
\input{sections/experimental_setup}

\input{sections/results}
\input{sections/discussion}
\input{sections/conclusion}
\input{sections/acknowledgment}
\bibliographystyle{IEEEtran}
\bibliography{references}
\end{document}

%% file: sections/abstract.tex
Robots deployed over long periods must learn to segment new classes while running in real time on embedded computers. Training datasets are usually annotated separately, with each labeling a single class. If classes are nested (e.g., disease lesions on a plant canopy), a negative label in one dataset can be false in another. Whether such a label can be trusted depends on the class relation, a dependence that existing continual segmentation methods do not model. We present Relation-Informed Teacher Evidence (RITE), a continual distillation framework that integrates one teacher per class into a single lightweight student. Its core mechanism, relation-informed supervision validity masking, uses known class relations to interpret teacher predictions on negative pixels: a confident subclass teacher marks the negative label as unreliable and replaces it with a soft target, whereas a confident disjoint-class teacher confirms it. Output distillation, feature alignment, prototype regularization, and a bounded replay buffer preserve earlier classes. On four vineyard classes (canopy, berry, downy mildew, and powdery mildew), RITE achieves 69.87\% mIoU, 9.05\% above the strongest compared continual segmentation method, with 0.95\% forgetting, and its mIoU stays between 68.95\% and 69.87\% across six training orders. On an NVIDIA Jetson AGX Orin onboard a vineyard robot, the student processes 4096\,\texttimes\,3000 images at 5.86 FPS, and its disease severity estimates closely match those of the teachers and of human scouting. Code is available at \url{https://anonymous.4open.science/r/RITE-8753/}.

%% file: sections/intro.tex
\section{Introduction}
\label{sec:intro}

Agricultural robots are increasingly deployed for field operations and plant phenotyping, and their perception systems face two practical challenges. First, perception must keep learning new semantic concepts as new robot tasks emerge over long-term deployment. A single robot may begin with plant canopy segmentation for leaf area index estimation, then add foliar anomaly identification for disease monitoring, and later fruit detection for yield and quality characterization. Second, perception must run in real time or near real time on embedded computers carried by the robot, while still processing the high-resolution images needed to resolve small targets such as early disease lesions~\cite{liu2026phytopatholobot}.

The first challenge creates a supervision problem for continual semantic segmentation. Datasets for new semantic classes are usually collected at different times and annotated for a single class, so each perception update will learn from partially labeled data (Fig.~\ref{fig:framework}(a)). Because each binary mask describes only one class, a negative pixel has two possible meanings: ``not this class'' or ``background.'' When classes are disjoint across datasets, the first meaning is correct, and only the second can fail, since the pixel may belong to a class annotated in another dataset. This is the background shift that class-incremental methods already model~\cite{mib,plop}. When classes are nested, even the first meaning can fail, because a superclass annotation may omit regions that also belong to a subclass. For example, foliar downy mildew (DM) and powdery mildew (PM) lesions occur within the plant canopy. Canopy masks include lesion pixels but may omit severely diseased or necrotic leaves, whereas disease masks treat non-lesion canopy as negative. Whether a negative label can be trusted therefore depends on how the annotated class relates to the class that occupies the pixel.

The second challenge is the limited computing power of field robots. Real-time onboard results enable timely management decisions, such as when and where to spray against fast-spreading diseases like DM and PM, and allow perception to drive target-specific actions~\cite{partel2019development} rather than only offline analysis. Keeping a separate model for each class would add inference cost with every update and soon exceed the compute budget of an embedded computer. Retaining all past data for joint retraining is also often impractical, especially when semantic classes are nested across different datasets requiring manual re-annotation. Agricultural robot perception therefore needs a single compact model that can absorb new classes over time without growing in size or retaining and relabeling all datasets.

Knowledge distillation can address both challenges at once. It transfers knowledge from multiple teacher models into one student model, which supports continual learning~\cite{mib,plop}, and the student can be optimized for embedded computers. However, two questions remain open: how to distill correctly when the teachers' datasets contain nested classes, and whether a small student can still perform the perception task well enough for field use. We therefore propose the \textbf{R}elation-\textbf{I}nformed \textbf{T}eacher \textbf{E}vidence (\textbf{RITE}) framework, which yields a single student model by continually integrating class-specific teacher models that are pretrained on separately annotated datasets in which classes may be nested. RITE interprets teacher predictions through class relations: a confident subclass teacher contradicts a negative label, so the pixel is removed from the supervised loss and relabeled with a soft target, whereas a confident disjoint-class teacher confirms it. We call this mechanism relation-informed supervision validity masking. Our specific contributions are:

\begin{itemize}
	\item We identify that, when separately annotated single-class datasets with nested classes are integrated, the reliability of a negative label depends on the class relation, and introduce relation-informed supervision validity masking, which screens or confirms negative labels based on teacher confidence and class relations.
	\item We develop a continual multi-teacher distillation framework that integrates new classes into a single student, combining output distillation, feature alignment, prototype regularization, and a bounded replay buffer.
	\item We deploy the student on an embedded computer of a vineyard robot for onboard, full-resolution inference, and validate it on a jointly annotated four-class test set and in field disease phenotyping.
\end{itemize}

%% file: sections/related_work.tex
\section{Related Work}
\label{sec:related_work}

\subsection{Knowledge Distillation}

Knowledge distillation (KD) trains a student model on the soft predictions of a teacher model~\cite{hinton2015distilling}. Later work also transfers intermediate features~\cite{romero2015fitnets} and relations among data examples~\cite{park2019relational}, which differ from the semantic relations among classes (nested or disjoint) in this work. Because the student does not need to share the architecture of its teacher, distillation is naturally capable of compressing large models into small ones that fit embedded hardware~\cite{hinton2015distilling,gou2021survey}.

Multi-teacher distillation extends KD to several teachers. Early methods average the outputs of teachers trained for the same task~\cite{you2017multiple}. Since an unreliable teacher can mislead the student, later methods weight each teacher per sample by its agreement with the ground truth~\cite{zhang2022camkd}. Continual distillation handles teachers that arrive sequentially: a student learns from each new teacher without keeping earlier ones~\cite{michel2026continual}. Earlier versions of the student can also serve as teachers that preserve what was learned. For example, in incremental classification with superclass and subclass labels, the previous and initial models preserve subclass and superclass knowledge, respectively~\cite{yu2022mtkd}. Recent work also distills multiple vision foundation models into a unified backbone one at a time, keeping the previously distilled model as a teacher~\cite{graft2026}.

Teachers covering different tasks or class sets can be unified by relating each teacher's classes to the full class set~\cite{vongkulbhisal2019unifying}, or used to pseudo-label classes that a dataset does not annotate~\cite{zhao2020unified}. Multi-dataset training instead reconciles different or overlapping label spaces~\cite{bevandic2022overlap}, and a teacher trained on one dataset can relabel the others, with a manually built taxonomy mapping that limits each pixel to classes compatible with its ground-truth label and corrects known labeling errors~\cite{datapriors}. These approaches assume that all datasets or teachers are available at once, and none of them resolves the in-distillation semantic inconsistency that arises when classes from separately annotated datasets are nested.

\subsection{Continual Semantic Segmentation}

Continual semantic segmentation is class-incremental learning applied to dense prediction. The central problem is catastrophic forgetting in which learning new classes degrades performance on earlier ones~\cite{delange2021continual}. Regularization, for example through output distillation~\cite{li2017lwf}, and replay of a small set of stored past samples~\cite{rebuffi2017icarl} keep the model size fixed, whereas parameter isolation~\cite{rusu2016progressive} grows the model with every update.

Dense prediction brings unique challenges. The first is background shift, as pixels labeled as background may belong to old or future classes. Existing methods address this shift in the supervised and distillation losses and initialize new classifiers from the background~\cite{mib}, preserve multiscale spatial feature statistics while pseudo-labeling background pixels with confident predictions for old classes~\cite{plop}, or detect old classes in the background by their feature distance to earlier class centroids and reduce their weight in the loss~\cite{bacs}. The second is plasticity for new classes. Unknown objects in the background can be marked as a separate class for future learning~\cite{ssul}, and new classifiers can be tuned in advance as transformations of old ones~\cite{xie2024early}. The third is settings beyond standard class-incremental learning, such as simultaneous shifts in classes, domains, and supervision~\cite{jascl}, or a class taxonomy in which new classes refine known ones~\cite{topics}.

\subsection{Onboard Perception for Agricultural Robots}

Early work on onboard perception crafted or optimized model architectures to meet the compute limits of field robots. Milioto et al. designed a lightweight network that segments crops and weeds in real time on a field robot~\cite{milioto2018realtime}, and near real-time disease detection and severity estimation has been demonstrated on a vineyard robot~\cite{liu2026phytopatholobot}. Knowledge distillation offers a more general route to compact models. EdgeSAM distills the segment anything model (SAM) into a CNN-based student that runs at over 30 frames per second (FPS) on a smartphone~\cite{zhou2023edgesam}, and in agriculture, distillation has fitted a fruit detector onto an embedded device~\cite{sun2024lightweight}. Each of these models is designed or distilled once for a fixed set of classes, whereas our work targets a student that keeps learning new classes after deployment.

%% file: sections/problem_formulation.tex
\section{Problem Formulation}
\label{sec:problem_formulation}

\begin{figure*}[!t]
\centering
\includegraphics[width=\textwidth]{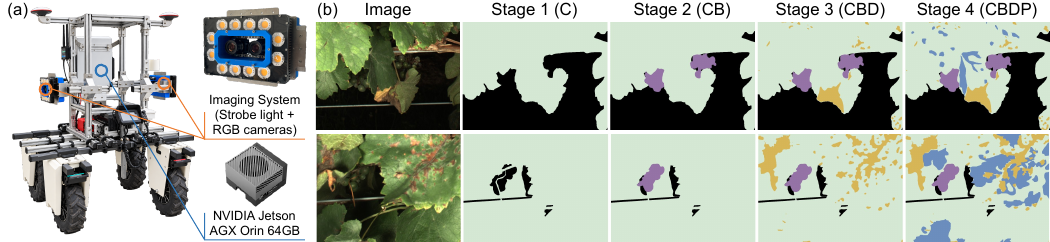}
\caption{Robotic platform and progressive class integration with RITE. (a) The platform with RGB cameras, strobe illumination, and an NVIDIA Jetson AGX Orin for onboard inference. (b) Student segmentation after each stage, as canopy, berry, DM, and PM are added in turn. Class colors follow Fig.~\ref{fig:framework}.}
\label{fig:robot_progression}
\end{figure*}

\subsection{Continual Multi-Teacher Distillation}

We consider \(K\) separately annotated datasets \(\mathcal D_1,\dots,\mathcal D_K\) that arrive sequentially. Dataset \(\mathcal D_k\) provides binary masks for one foreground class and comes with a teacher trained on it, and the index \(k\) denotes both the class and its teacher.

At stage \(t\), the student learns from \(\mathcal D_t\), a replay buffer of at most \(B_{\mathrm{mem}}\) samples from earlier datasets, and the frozen teachers received so far, \(\mathcal A_t=\{1,\dots,t\}\). The classes and their relations are specified in advance, but each dataset and its teacher become available only at their stage, so earlier data outside the buffer and future teachers are unavailable. The objective is a single lightweight student of fixed architecture that segments every class introduced up to stage \(t\).

\subsection{Base-Class Representation of Class Relations}

Classes may be nested, as a superclass contains the regions of its subclasses. We express the known class relations through a set \(\mathcal Z\) of mutually exclusive base classes and represent each class \(c\) by a subset \(S_c\subseteq\mathcal Z\), following the union-of-classes representation for overlapping label sets~\cite{bevandic2022overlap}. For example, with the classes leaf, lesion on leaves, and fruit, the base classes are background, healthy leaf, lesion, and fruit. Leaf is represented by \{healthy leaf, lesion\}, and lesion and fruit by themselves. The student predicts base-class probabilities \(p_\theta(a\mid x)\) for an image \(x\), and the probability of class \(c\) is
\begin{equation}
m_c(x)=\sum_{a\in S_c}p_\theta(a\mid x),
\end{equation}
where the pixel index is omitted. A positive label for class \(c\) thus supervises membership in \(S_c\), and a negative label its complement, without forcing other classes into background.

Two relations between a teacher's class \(k\) and an annotated class \(c\) are used in Sec.~\ref{sec:method}: \(k\) is a strict subclass of \(c\) if \(S_k\subsetneq S_c\), as lesion is of leaf, and \(k\) is disjoint from \(c\) if \(S_k\cap S_c=\varnothing\), as fruit is from leaf.

\subsection{Reliability of Negative Labels}

A negative label of class \(c\) is correct only if the pixel belongs to a base class outside \(S_c\). If all classes are pairwise disjoint, a pixel that belongs to any other class satisfies this condition, so evidence of another class always supports the negative label, and the setting reduces to continual segmentation from single-class masks. Nested semantics breaks this: where a strict subclass of \(c\) is present, the pixel also belongs to \(c\), and its negative label is a false negative. Because the dataset annotates only \(c\), the class present at the pixel, and hence the reliability of its negative label, is unknown at training time, and RITE infers it from the teachers (Sec.~\ref{sec:method}).

%% file: sections/method.tex
\section{Method}
\label{sec:method}

RITE integrates sequentially arriving class-specific teachers into a single lightweight student (Fig.~\ref{fig:framework}). Its core mechanism, \textbf{relation-informed supervision validity masking} (validity masking for short), uses class relations to decide how teacher predictions change the supervision on negative labels. Output distillation, feature alignment, and prototype regularization then transfer and retain knowledge.

In the vineyard scenario with four classes, canopy masks include foliar DM and PM lesions. Thus \(\mathcal Z=\{\mathrm{bg},C_o,B,D,P\}\) denotes background, canopy excluding lesions, berry, DM, and PM, with \(S_C=\{C_o,D,P\}\), \(S_B=\{B\}\), \(S_D=\{D\}\), and \(S_P=\{P\}\). DM and PM are therefore strict subclasses of canopy, and all other class pairs are disjoint.

\subsection{Relation-Informed Supervision Validity Masking}

For a training image annotated for class $c$, let $y_c$ be its binary mask. Each available teacher $k\in\mathcal A_t$ predicts a foreground probability $q_k$. Per pixel, we collect the strongest evidence from strict-subclass and disjoint-class teachers:
\begin{equation}
e_c=\max_{k\in\mathcal A_t:\,S_k\subsetneq S_c}q_k,\qquad
d_c=\max_{k\in\mathcal A_t:\,S_k\cap S_c=\varnothing}q_k,
\end{equation}
with an empty maximum defined as zero. Given a confidence threshold $\tau$, each negative is screened, confirmed, or retained:
\begin{equation}
\begin{aligned}
s_c&=\mathbf 1[y_c=0]\,\mathbf 1[e_c\geq\tau],\\
h_c&=\mathbf 1[y_c=0]\,(1-s_c)\,\mathbf 1[d_c\geq\tau],\\
v'_c&=1-s_c.
\end{aligned}
\end{equation}
The mask $s_c$ marks \emph{screened} negatives: a confident subclass prediction indicates that the pixel likely belongs to $c$ (e.g., a diseased leaf omitted from a canopy mask), so its label is removed from the supervised loss. The mask $h_c$ marks \emph{confirmed} negatives, whose label is supported by a confident disjoint-class prediction. The supervision validity mask $v'_c$ keeps all remaining pixels, including every annotated positive, under their original labels. The factor $(1-s_c)$ gives screening priority when both kinds of evidence are confident.

The supervised loss combines binary cross-entropy (BCE) and Dice loss on $v'_c$. Screened pixels receive the soft target $e_c$ (soft recovery), and confirmed negatives receive an additional penalty (negative confirmation):
\begin{align}
\mathcal{L}_{\mathrm{sup}}&=\left\langle\operatorname{BCE}(m_c,y_c)\right\rangle_{v'_c}+\mathcal{L}_{\mathrm{Dice}}(m_c,y_c;v'_c),\\
\mathcal{L}_{\mathrm{rec}}&=\left\langle\operatorname{BCE}(m_c,e_c)\right\rangle_{s_c},\quad
\mathcal{L}_{\mathrm{neg}}=\left\langle-\log(1-m_c)\right\rangle_{h_c},
\end{align}
where $\langle\cdot\rangle_M$ denotes the average over the pixels selected by mask $M$. $\mathcal{L}_{\mathrm{rec}}$ and $\mathcal{L}_{\mathrm{neg}}$ are averaged over images with nonempty masks and are zero if none exist.

\subsection{Teacher-Guided Knowledge Transfer}

Output distillation transfers each available teacher's prediction $q_k$ to the corresponding student class probability $m_k$. Let $b_T(u)=\operatorname{softmax}([\log(1-u),\log u]/T)$ be the binary distribution with temperature $T$. Distillation acts on the original negative pixels of the annotated class, $g=\mathbf 1[y_c=0]$, while positives are handled by $\mathcal{L}_{\mathrm{sup}}$:
\begin{equation}
\mathcal{L}_{\mathrm{KD}}=\frac{T^2}{|\mathcal A_t|}\sum_{k\in\mathcal A_t}\left\langle\operatorname{KL}\!\left(b_T(q_k)\,\|\,b_T(m_k)\right)\right\rangle_g .
\end{equation}
Since $g$ does not depend on $v'_c$, a screened pixel keeps its teacher targets in distillation.

To transfer intermediate representations, a learned $1\times1$ projection $A_k$ maps the student features $f^{\mathrm{st}}$ into the feature space of teacher $k$:
\begin{equation}
\mathcal{L}_{\mathrm{feat}}=\frac{1}{|\mathcal A_t|}\sum_{k\in\mathcal A_t}\frac{1}{C_{\mathrm{al}}U}\sum_{u=1}^{U}\left\|A_kf^{\mathrm{st}}(u)-f_k^{\mathrm{te}}(u)\right\|_2^2,
\end{equation}
where $u$ indexes the $U$ feature locations, $f_k^{\mathrm{te}}$ are the frozen features of teacher $k$, and $C_{\mathrm{al}}$ is the number of aligned channels. The projections are used only during training.

\subsection{Prototype Regularization}

Prototype regularization limits the drift of class-specific student features across stages. Let $\widetilde f^{\mathrm{st}}$ be the channel-normalized student features and $\mu_c$ the running prototype of class $c$. The set of feature locations $P_c$ contains the annotated positives of class $c$. On replay images not annotated for $c$, it also contains locations where the teacher of $c$ is confident ($q_c>\tau_p$). The loss is
\begin{equation}
\mathcal{L}_{\mathrm{proto}}=\frac{1}{|\mathcal C_{\mathrm{valid}}|}\sum_{c\in\mathcal C_{\mathrm{valid}}}\left\langle\frac{\left\|\widetilde f^{\mathrm{st}}-\operatorname{sg}(\mu_c)\right\|_2^2}{C_{\mathrm{st}}}\right\rangle_{P_c},
\end{equation}
where $\mathcal C_{\mathrm{valid}}$ contains the classes with an initialized prototype and nonempty $P_c$, $C_{\mathrm{st}}$ is the student feature dimension, and $\operatorname{sg}(\cdot)$ stops gradients through the prototype. Each prototype is initialized from the first features available for its class and updated after the loss is computed:
\begin{equation}
\mu_c\leftarrow\beta\mu_c+(1-\beta)\operatorname{mean}_{u\in P_c}\widetilde f^{\mathrm{st}}(u).
\end{equation}

\subsection{Sequential Student Training}

The complete training objective is
\begin{equation}
\begin{aligned}\mathcal{L}={}&\mathcal{L}_{\mathrm{sup}}+\mathcal{L}_{\mathrm{KD}}+\lambda_R(\mathcal{L}_{\mathrm{rec}}+\mathcal{L}_{\mathrm{neg}})\\&+\lambda_F \mathcal{L}_{\mathrm{feat}}+\lambda_P \mathcal{L}_{\mathrm{proto}},\end{aligned}
\end{equation}
where $\lambda_R$, $\lambda_F$, and $\lambda_P$ weight validity masking, feature alignment, and prototype regularization.

At each stage, the student is initialized from the best validation checkpoint of the preceding stage and learns from batches balanced between current and replay images.

%% file: sections/experimental_setup.tex
\section{Experimental Setup}
\label{sec:experimental_setup}

\begin{figure*}[!t]
\centering
\includegraphics[width=\textwidth]{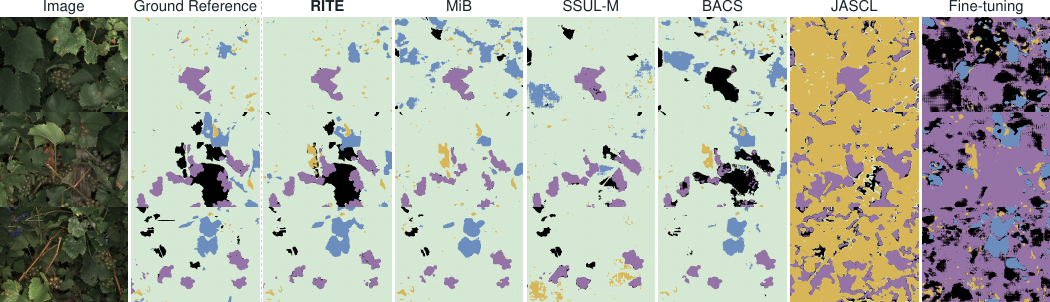}
\caption{Qualitative comparison of RITE with baselines on the jointly annotated four-class test set. Class colors follow Fig.~\ref{fig:framework}, and black denotes background.}
\label{fig:baseline_qualitative}
\end{figure*}

\subsection{Datasets}

We used four separately annotated vineyard datasets for canopy, berry, DM, and PM, abbreviated C, B, D, and P (Table~\ref{tab:data}). Images were captured at \(4096\times3000\) resolution and 2~FPS by a robotic platform (Fig.~\ref{fig:robot_progression}(a)) and cropped into \(1024\times750\) patches for annotation and training. The canopy and berry datasets share some images, which are annotated separately for each class.

All four classes were also evaluated on a jointly annotated test set of 200 patches of \(1024\times750\) pixels. It shares no patch with the class-specific datasets, and its labels are mutually exclusive, with canopy excluding lesions. The student's canopy prediction is therefore taken as \(C_o\) rather than \(m_C\).

\input{tables/table_1_datasets}

\subsection{Single-Class and Continual Multi-Teacher Distillation}

For each dataset, a SAM-CLIP teacher~\cite{LIN2026} was trained on the training split and then frozen. Each teacher used the adapter configuration recommended in that work, with trainable encoder and decoder. The student was EdgeSAM~\cite{zhou2023edgesam}.

A separate student was first distilled from each teacher alone, without replay, so validity masking was inactive. This single-class distillation verified that the lightweight student can learn from each teacher, and its results served as the baseline for continual multi-teacher distillation.

In continual multi-teacher distillation, a single student learned the classes in default order $\mathrm{C}\rightarrow\mathrm{B}\rightarrow\mathrm{D}\rightarrow\mathrm{P}$, and five other orders were evaluated to assess order sensitivity. At each stage, one new dataset and its frozen teacher became available, and the replay buffer held at most \(B_{\mathrm{mem}}=128\) samples, each an image with its single-class mask, drawn at random with equal quotas per class.

AdamW was used with an initial learning rate of \(10^{-4}\), a weight decay of 0.01, and a batch size of 8. Each stage was trained for 200 to 400 epochs, with validation every five epochs on the class of the current dataset, and was stopped early once the validation score did not improve for 40 epochs. The hyperparameters were set empirically and fixed across stages: \(\tau=0.8\), \(T=2\), \(\tau_p=0.85\), \(\beta=0.95\), \(\lambda_R=0.1\), \(\lambda_F=0.1\), and \(\lambda_P=0.05\). All experiments were repeated with five random seeds to report the mean \(\pm\) standard deviation (SD).

\subsection{Baselines, Ablation, and Sensitivity}

Four types of baselines were evaluated by using EdgeSAM as the model.

\textbf{Naive merge:} All datasets were pooled for joint training without teachers, treating every pixel outside the annotated class as background.

\textbf{Copy-paste augmentation:} Berry regions were pasted at random onto canopy images, and DM and PM lesions were pasted only within canopy areas to respect the class nesting. The resulting dataset was used for model training.

\textbf{Fine-tuning:} The student was trained sequentially on the current dataset only, starting from the preceding checkpoint.

\textbf{Continual segmentation baselines:} We adapted MiB~\cite{mib}, PLOP~\cite{plop}, SSUL-M (SSUL with a replay memory)~\cite{ssul}, PLOP + NeST~\cite{xie2024early}, BACS~\cite{bacs}, and JASCL~\cite{jascl} to our sequential binary-mask supervision, keeping each method's mechanism for background handling, distillation, pseudo-labeling, or retention.

\textbf{Ablation and sensitivity:} We evaluated all eight combinations of validity masking, feature alignment, and prototype regularization. The supervised loss and output distillation were always active, and the variant without any of the three components was called Simple KD. All variants used the base-class representation of Sec.~\ref{sec:problem_formulation}, so the variants without validity masking applied union-of-classes supervision~\cite{bevandic2022overlap} in the continual setting. All other settings were the same across variants. For the complete model, we also varied the confidence threshold \(\tau\) from 0.5 to 0.95.

Segmentation was evaluated by intersection over union (IoU). Per-class IoU and forgetting used the class-specific test splits, with \(m_C\) used for the canopy dataset, and mIoU, the mean IoU over the four classes, used the jointly annotated test set. Forgetting~\cite{chaudhry2018rwalk} is the mean drop (\%) from the best earlier IoU of each class learned before the final stage to its final-stage IoU.

\subsection{Real-Time Onboard Field Deployment}

We deployed the student on a robotic platform with an NVIDIA Jetson AGX Orin (64 GB). Each image (\(4096\times3000\)) was divided into non-overlapping patches, which were processed as one batch and stitched into a full-resolution segmentation map without blending at patch borders, as this had a negligible effect on downstream phenotyping~\cite{LIN2026}. End-to-end throughput, including patch extraction and stitching, was measured for sixteen \(1024\times750\) or four \(2048\times1500\) patches per image, with FP16 precision and with or without TensorRT optimization using CUDA Graph and mapped memory. A processing throughput above the 2~FPS acquisition rate was considered satisfactory~\cite{liu2026phytopatholobot}. The robot was deployed in a pathology vineyard, and disease severity estimated from the segmentation maps was compared with human scouting on 480 grapevine panels following the protocol of~\cite{liu2026phytopatholobot}, with agreement quantified by the mean absolute error (MAE) and the Pearson correlation coefficient $r$.

\input{tables/table_4_baselines}

%% file: tables/table_1_datasets.tex
\begin{table}[t]
\centering\footnotesize
\setlength{\tabcolsep}{3pt}
\caption{Dataset splits in patches and IoU of the SAM-CLIP teachers and single-class EdgeSAM students on the test splits.}
\label{tab:data}
\begin{tabular*}{\columnwidth}{@{\extracolsep{\fill}}lccccc@{}}
\toprule
Dataset & Train & Val. & Test & Teacher IoU (\%) & Student IoU (\%) \\
\midrule
Canopy (C) & $100$ & $32$ & $32$ & $97.34$ & $97.31\pm0.58$ \\
Berry (B) & $170$ & $60$ & $60$ & $88.33$ & $85.23\pm0.89$ \\
DM (D) & $150$ & $50$ & $50$ & $71.60$ & $68.93\pm0.56$ \\
PM (P) & $105$ & $35$ & $35$ & $64.12$ & $61.32\pm0.61$ \\
\midrule
Four-class set & --- & --- & $200$ & --- & --- \\
\bottomrule
\end{tabular*}
\end{table}

%% file: tables/table_4_baselines.tex
\begin{table}[t]
\centering\footnotesize
\setlength{\tabcolsep}{2pt}
\renewcommand{\arraystretch}{1.05}
\caption{Comparison with baselines. mIoU uses the four-class test set and forgetting the class-specific test splits.}
\label{tab:baseline}
\begin{tabular*}{\columnwidth}{@{\extracolsep{\fill}}lr@{\extracolsep{0pt}}l@{\extracolsep{\fill}}r@{\extracolsep{0pt}}l@{}}
\toprule
Method & \multicolumn{2}{c}{mIoU (\%)} & \multicolumn{2}{c}{Forgetting (\%)} \\
\midrule
Naive merge & $18.83$ & ${}\pm 4.52$ & \multicolumn{2}{c}{---} \\
Copy-paste augmentation & $39.59$ & ${}\pm 3.63$ & \multicolumn{2}{c}{---} \\
Fine-tuning & $20.96$ & ${}\pm 3.61$ & $40.03$ & ${}\pm 1.01$ \\

\midrule
MiB ([\citen{mib}], 2020) & $60.82$ & ${}\pm 0.61$ & $1.09$ & ${}\pm 0.49$ \\
PLOP ([\citen{plop}], 2021) & $51.24$ & ${}\pm 1.73$ & $17.69$ & ${}\pm 0.86$ \\
SSUL-M ([\citen{ssul}], 2021) & $45.12$ & ${}\pm 1.54$ & $1.03$ & ${}\pm 0.54$ \\
PLOP + NeST ([\citen{xie2024early}], 2024) & $50.96$ & ${}\pm 1.53$ & $19.21$ & ${}\pm 3.16$ \\
BACS ([\citen{bacs}], 2024) & $53.02$ & ${}\pm 3.76$ & $6.44$ & ${}\pm 1.50$ \\
JASCL ([\citen{jascl}], 2026) & $28.95$ & ${}\pm 1.85$ & $23.44$ & ${}\pm 1.92$ \\
\midrule
\textbf{RITE (ours)} & $\mathbf{69.87}$ & $\mathbf{{}\pm 0.72}$ & $\mathbf{0.95}$ & $\mathbf{{}\pm 0.18}$ \\
\bottomrule
\end{tabular*}
\end{table}

%% file: sections/results.tex
\section{Results}
\label{sec:results}
\input{tables/table_5_ablation}
\input{tables/table_6_tau_sensitivity}
\input{tables/table_7_order}

\subsection{Single-Class and Continual Multi-Teacher Distillation}

The IoU difference between each teacher and its single-class student was within 3.10\%, suggesting that EdgeSAM as a lightweight student was sufficient to learn from the teachers (Table~\ref{tab:data}). With RITE, a single student learned the four classes in turn with little forgetting of the earlier ones (Fig.~\ref{fig:robot_progression}(b) and Table~\ref{tab:order}). After the final stage, it reached 97.19\%, 81.89\%, 70.65\%, and 63.72\% IoU on the four classes. Compared with the single-class baseline, canopy was nearly unchanged (0.12\% lower), berry was 3.34\% lower, and DM and PM were 1.72\% and 2.40\% higher. A likely reason for the gains on DM and PM was that, in RITE, the confident predictions of one disease teacher confirmed the negative labels of the other, which helped the student separate the two classes.

\subsection{Comparison with Baselines}
RITE achieved the highest mIoU (69.87\%) on the jointly annotated four-class test set  and the lowest mean forgetting (0.95\%) on the class-specific test splits (Table~\ref{tab:baseline}). Even with all four datasets available for joint training, naive merge achieved only 18.83\% mIoU. Copy-paste augmentation raised mIoU only to 39.59\%, as lesions already present in the canopy images retained their canopy labels. Fine-tuning on each new dataset in turn yielded 20.96\% mIoU and the highest forgetting (40.03\%). The continual segmentation baselines substantially reduced forgetting but still yielded lower mIoU than RITE. MiB and SSUL-M both showed little forgetting (1.09\% and 1.03\%, respectively), yet their mIoU scores were 60.82\% and 45.12\%. RITE achieved an absolute gain of 9.05\% in mIoU over MiB, the strongest baseline.

Because the original canopy masks include disease lesions, a model can retain its canopy IoU while labeling lesions as canopy, which the jointly annotated test set penalizes. In the bottom row of Fig.~\ref{fig:baseline_qualitative}, SSUL-M segmented the two large PM lesions near the top of the image as canopy, whereas RITE identified both as PM. In the top row, MiB overestimated the extent of PM lesions, while RITE more closely matched the annotated lesion boundaries.

\subsection{Ablation and Sensitivity}
Validity masking was the largest contributor to the improvement from RITE followed by feature alignment and prototype regularization (Table~\ref{tab:ablation}). Compared with Simple KD, validity masking alone raised mIoU to 64.93\% and lowered forgetting to 1.32\%, whereas feature alignment or prototype regularization alone yielded 51.02\% or 49.21\%. Furthermore, with validity masking, adding feature alignment increased mIoU from 64.93\% to 67.93\%, and the model trained with all three components achieved the highest (69.87\%). However, without validity masking, feature alignment and prototype regularization together reached only 55.42\%. These confirmed the efficacy of the proposed validity masking mechanism in RITE.

Validity masking gave stable performance across a wide range of confidence threshold ($\tau$) values (Table~\ref{tab:tau}). For $\tau$ between 0.5 and 0.9, mIoU varied by at most 1.14\% and forgetting by at most 0.67\%, and model performance in this range remained at least 7.91\% above the strongest baseline. At $\tau=0.95$, however, mIoU dropped to 55.58\%, close to RITE without validity masking (55.42\%), because few teacher predictions were confident enough to trigger masking and most false negatives remained in the supervision.

\begin{figure}[!t]
\centering
\includegraphics[width=\columnwidth]{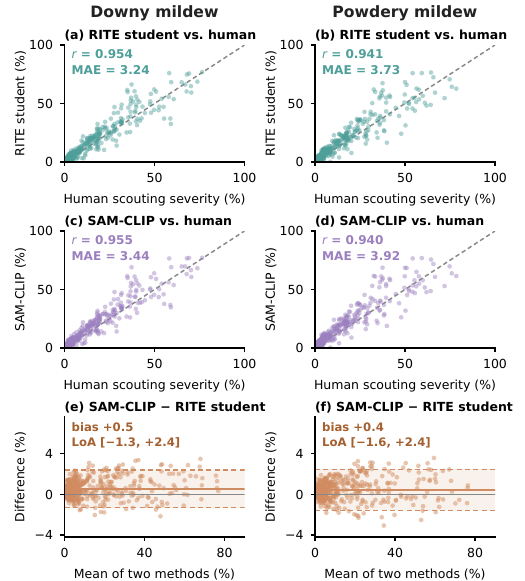}
\caption{Disease severity estimates compared with human scouting for DM (left) and PM (right). (a--d) Student and SAM-CLIP teacher estimates, with dashed lines indicating perfect agreement. (e--f) Bland--Altman plots of the teacher--student difference. $r$: Pearson correlation, LoA: limits of agreement.}
\label{fig:phenotyping}
\end{figure}

\subsection{Robustness to Training Order}
RITE showed consistent gains across different training orders (Table~\ref{tab:order}). Compared with the default order, other orders changed mIoU by at most 1\% and forgetting by at most 0.28\%, indicating stable overall performance for the vineyard robot scenario. Per-class IoU varied slightly more, by up to 2.61\% for DM, but no systematic relationship was observed between training order and per-class performance. Even the worst order ($\mathrm{B}\rightarrow\mathrm{D}\rightarrow\mathrm{P}\rightarrow\mathrm{C}$) reached an mIoU 8.13\% higher than the strongest baseline, suggesting that the improvement from RITE was robust and did not depend on the order in which classes arrived.

\subsection{Real-Time Onboard Field Deployment}
The student met the onboard computing requirement on the Jetson AGX Orin regardless of the patch configuration and TensorRT optimization (Table~\ref{tab:edge}). With TensorRT, it ran at 5.86 full-resolution FPS with sixteen patches per image and 15.62 FPS with four. Even the lowest throughput (3.24 FPS, sixteen patches without TensorRT) exceeded the 2~FPS requirement for onboard vineyard applications~\cite{liu2026phytopatholobot}.

The student also preserved the accuracy of the teachers in disease severity estimation (Fig.~\ref{fig:phenotyping}). Compared with human scouting, the student achieved Pearson correlations of $r=0.954$ for DM and $r=0.941$ for PM, with MAEs of 3.24\% and 3.73\%, nearly identical to the teachers, and the mean teacher--student difference in the Bland--Altman comparison was at most 0.5\%. These results therefore suggested that a single onboard student can replace the DM and PM teachers in disease severity estimation without accuracy loss.

\input{tables/table_8_edge}

%% file: tables/table_5_ablation.tex
\begin{table}[t]
\centering\footnotesize\setlength{\tabcolsep}{2pt}
\caption{Ablation of RITE components. The first row is Simple KD.}
\label{tab:ablation}
\begin{tabular*}{\columnwidth}{@{\extracolsep{\fill}}ccccc@{}}
\toprule
\begin{tabular}[c]{@{}c@{}}Validity\\masking\end{tabular} & \begin{tabular}[c]{@{}c@{}}Feature\\alignment\end{tabular} & \begin{tabular}[c]{@{}c@{}}Prototype\\regularization\end{tabular} & mIoU (\%) & Forgetting (\%) \\
\midrule
--- & --- & --- & $48.94\pm1.47$ & $3.70\pm1.77$ \\
 &  & $\checkmark$ & $49.21\pm0.63$ & $1.78\pm0.30$ \\
 & $\checkmark$ &  & $51.02\pm0.93$ & $1.67\pm0.41$ \\
 & $\checkmark$ & $\checkmark$ & $55.42\pm0.78$ & $1.28\pm0.20$ \\
$\checkmark$ &  &  & $64.93\pm0.70$ & $1.32\pm0.17$ \\
$\checkmark$ &  & $\checkmark$ & $65.30\pm0.19$ & $1.11\pm0.18$ \\
$\checkmark$ & $\checkmark$ &  & $67.93\pm0.85$ & $0.98\pm0.36$ \\
$\checkmark$ & $\checkmark$ & $\checkmark$ & $\mathbf{69.87\pm0.72}$ & $\mathbf{0.95\pm0.18}$ \\
\bottomrule
\end{tabular*}
\end{table}

%% file: tables/table_6_tau_sensitivity.tex
\begin{table}[t]
\centering\footnotesize
\setlength{\tabcolsep}{1.5pt}
\renewcommand{\arraystretch}{1.05}
\caption{Sensitivity to the confidence threshold $\tau$.}
\label{tab:tau}
\begin{tabular*}{\columnwidth}{@{\extracolsep{\fill}}lcc@{}}
\toprule
$\tau$ & mIoU (\%) & Forgetting (\%) \\
\midrule
$0.50$ & $68.94\pm0.45$ & $0.52\pm0.32$ \\
$0.65$ & $68.97\pm0.51$ & $0.29\pm0.23$ \\
$0.80$ & $\mathbf{69.87\pm0.72}$ & $0.95\pm0.18$ \\
$0.90$ & $68.73\pm0.80$ & $0.96\pm0.30$ \\
$0.95$ & $55.58\pm0.47$ & $1.76\pm0.27$ \\
\bottomrule
\end{tabular*}
\end{table}

%% file: tables/table_7_order.tex
\begin{table*}[t]
\centering\footnotesize\setlength{\tabcolsep}{4pt}
\caption{Final performance for six training orders. Per-class IoU uses the class-specific test splits and mIoU the four-class test set.}
\label{tab:order}
\sisetup{mode=math,separate-uncertainty=true,table-align-uncertainty=true}
\renewcommand{\arraystretch}{1.05}
\begin{tabular*}{\textwidth}{@{\extracolsep{\fill}}l*{5}{S[table-format=2.2(2)]}c@{}}
\toprule
Training order & {Canopy IoU (\%)} & {Berry IoU (\%)} & {DM IoU (\%)} & {PM IoU (\%)} & {mIoU (\%)} & Forgetting (\%) \\
\midrule
$\mathrm{C}\rightarrow\mathrm{B}\rightarrow\mathrm{D}\rightarrow\mathrm{P}$ & 97.19 +- 0.59 & 81.89 +- 1.02 & 70.65 +- 0.83 & 63.72 +- 0.90 & 69.87 +- 0.72 & $0.95\pm0.18$ \\
$\mathrm{B}\rightarrow\mathrm{C}\rightarrow\mathrm{P}\rightarrow\mathrm{D}$ & 97.12 +- 0.21 & 80.56 +- 1.13 & 70.12 +- 0.31 & 63.82 +- 0.27 & 69.14 +- 0.41 & $0.91\pm0.19$ \\
$\mathrm{D}\rightarrow\mathrm{P}\rightarrow\mathrm{C}\rightarrow\mathrm{B}$ & 97.18 +- 0.25 & 81.18 +- 0.89 & 69.58 +- 0.37 & 62.05 +- 0.30 & 69.58 +- 0.34 & $0.82\pm0.13$ \\
$\mathrm{C}\rightarrow\mathrm{D}\rightarrow\mathrm{P}\rightarrow\mathrm{B}$ & 97.29 +- 0.21 & 80.03 +- 0.91 & 69.74 +- 0.38 & 61.98 +- 0.32 & 69.78 +- 0.55 & $1.02\pm0.28$ \\
$\mathrm{P}\rightarrow\mathrm{C}\rightarrow\mathrm{B}\rightarrow\mathrm{D}$ & 97.17 +- 0.18 & 80.73 +- 0.94 & 68.89 +- 0.35 & 63.22 +- 0.31 & 69.75 +- 0.63 & $0.67\pm0.10$ \\
$\mathrm{B}\rightarrow\mathrm{D}\rightarrow\mathrm{P}\rightarrow\mathrm{C}$ & 97.85 +- 0.19 & 79.61 +- 0.96 & 68.04 +- 0.31 & 62.62 +- 0.35 & 68.95 +- 0.74 & $0.90\pm0.18$ \\
\bottomrule
\end{tabular*}
\end{table*}

%% file: tables/table_8_edge.tex
\begin{table}[t]
\centering\footnotesize
\setlength{\tabcolsep}{2pt}
\renewcommand{\arraystretch}{1.05}
\caption{Student throughput on the Jetson AGX Orin (64 GB). TRT: TensorRT with CUDA Graph and mapped memory.}
\label{tab:edge}
\begin{tabular*}{\columnwidth}{@{\extracolsep{\fill}}lcccc@{}}
\toprule
Setup & \shortstack{Patch size\\(pixels)} & \shortstack{Batch\\size} & \shortstack{Patch\\FPS} & \shortstack{Full-image\\FPS} \\
\midrule
FP16 w/ TRT & $1024\times750$ & $16$ & $93.76$ & $5.86$ \\
FP16 w/o TRT & $1024\times750$ & $16$ & $51.84$ & $3.24$ \\
\midrule
FP16 w/ TRT & $2048\times1500$ & $4$ & $62.48$ & $15.62$ \\
FP16 w/o TRT & $2048\times1500$ & $4$ & $35.14$ & $8.79$ \\
\bottomrule
\end{tabular*}
\end{table}

%% file: sections/discussion.tex
\section{Discussion}
\label{sec:discussion}

RITE differs from the compared methods in that it resolves semantic inconsistency directly in the training labels, before knowledge is transferred to the student. Methods designed for background shift, such as MiB, SSUL-M, and BACS, determine how pixels outside the annotated class are treated without considering class relations. Under single-class masks, however, the appropriate treatment of these pixels depends on such relations. This explains why MiB and SSUL-M retain earlier classes well but integrate all four classes less accurately (Table~\ref{tab:baseline}). JASCL, which addresses joint changes in classes, domains, and supervision, replays prototypes that receive both foreground and background labels for the same regions under single-class masks. This behavior is reflected in the canopy regions assigned to DM in Fig.~\ref{fig:baseline_qualitative}. The result indicates a mismatch between JASCL and the supervision challenge in this study, rather than a limitation of JASCL in its intended setting. In contrast, RITE determines for each pixel whether a negative label should be screened, confirmed, or retained. Because validity masking modifies only the training targets, it introduces no additional inference cost, and the deployed student has the same architecture and runtime as Simple KD.

RITE also has three limitations. First, the class relations must be known, reliable, and specified in advance. This requirement is usually reasonable for agricultural robots, because agricultural taxonomies are well established. Second, validity masking depends on teacher confidence. A confidently wrong teacher can screen a correct negative label or confirm an incorrect one, although the stable results for $\tau$ between 0.5 and 0.9 (Table~\ref{tab:tau}) show that performance does not depend on the exact threshold. Third, the experiments cover four classes of a single crop with one level of semantic nesting. Extending RITE to other crops, domains with nested classes, or deeper class hierarchies requires further investigation.

%% file: sections/conclusion.tex
\section{Conclusion}
\label{sec:conclusion}

We introduced RITE, a continual multi-teacher distillation framework that integrates separately annotated single-class datasets, whose classes may be nested, into a single lightweight segmentation model. Its validity masking uses teacher confidence and known class relations to decide whether each negative label should be screened, confirmed, or retained. In the vineyard scenario with four classes, RITE achieved the highest mIoU and the lowest forgetting among the compared methods and remained robust to the training order. In field trials, the resultant student ran in real time on full-resolution images and provided disease severity estimates that agreed closely with those of the teachers and with human scouting.

%% file: sections/acknowledgment.tex
\section*{Acknowledgment}
OpenAI Codex and Anthropic Claude assisted with code development, experiment execution, and language editing. The authors reviewed all generated code and text, verified the results, and take full responsibility for this work.